# PatientSpace: A multimodal graph-based latent representation framework for modeling neurodegenerative disease heterogeneity

Dorian Manouvriez[a]; Grégory Kuchcinski[a b c]; Simon Lecerf[b d]; Hélène Lahousse[e]; Antoine Rogeau[f]; Nicolas Villain[g h], Aurélie Kas[f i]; Nadya Pyatigorskaya[g j]; Mathilde Nguyen[g]; Sonja Petrovic[g k]; James H. Cole[l m]; Mariam Zabihi[l n o]; Barnabé Hache[b], Maxime Bertoux[b d]; Thibaud Lebouvier[b d]; Vincent Roca[a]; Renaud Lopes[a b e], for the Alzheimer’s Disease Neuroimaging Initiative[1], for the Frontotemporal Lobar Degeneration Neuroimaging Initiative[2], for the MEMENTO study group[3], for the SOCRATES study group[4]

[a] Univ. Lille, CNRS, Inserm, CHU Lille, Institut Pasteur de Lille, US 41 - UAR 2014 - PLBS, F-59000 Lille, France

[b] Univ. Lille, Inserm, CHU Lille, U1172 - LilNCog - Lille Neuroscience & Cognition, F-59000 Lille, France

[c] CHU Lille, Département de Neuroradiologie, F-59000 Lille, France

[d] CHU Lille, Département de Neurologie, F-59000 Lille, France

[e] CHU Lille, Département de Médecine Nucléaire, F-59000 Lille, France

[f] Assistance Publique-Hopitaux de Paris (AP-HP) , Hôpital de la Pitié-Salpétrière, Department of Nuclear Medicine, Paris France

[g] Institut du Cerveau, Sorbonne Université, Inserm U 1127, CNR UMR 7225, Paris France

[h] Assistance Publique-Hopitaux de Paris (AP-HP) , Hôpital de la Pitié-Salpétrière Department of Neurology, Paris France

[i] Laboratoire d’Imagerie Biomédicale, Sorbonne Université, Inserm U 1146, UMR 7371, Paris, France

[j] Assistance Publique-Hopitaux de Paris (AP-HP) , Hôpital de la Pitié-Salpétrière, Department of Neuroradiology, Paris France

[k] Oncology Institute of Vojvodina, Center for Diagnosis Imaging, Sremska Kamenica, Serbia

[l] Hawkes Institute, Department of Computer Science, University College London, London, United Kingdom

[m] Dementia Research Centre, Queen Square Institute of Neurology, University College London, London, United Kingdom

[n] Department of Cognitive Neuroscience, Radboud University Medical Center, Nijmegen, the Netherlands

[o] German Center for Mental Health (DZPG), Tubingen, Germany

1 Data used in preparation of this article were obtained from the Alzheimer's Disease Neuroimaging Initiative (ADNI) database (adni.loni.usc.edu). As such, the investigators 1 within the ADNI contributed to the design and implementation of ADNI and/or provided data but did not participate in the analysis or writing of this report. A complete listing of ADNI investigators can be found at: http://adni.loni.usc.edu/wp-content/uploads/how_to_apply/ADNI_Acknowledgement_List. pdf

2 Data used in preparation of this article were obtained from the Frontotemporal Lobar Degeneration Neuroimaging Initiative (FTLDNI) database. The investigators at NIFD/FTLDNI contributed to the design and implementation of FTLDNI and/or provided data, but did not participate in analysis or writing of this report (unless otherwise listed). The FTLDNI investigators included the following individuals:

Howard Rosen; University of California, San Francisco (PI)

Bradford C. Dickerson; Harvard Medical School and Massachusetts General Hospital

Kimoko Domoto-Reilly; University of Washington School of Medicine

David Knopman; Mayo Clinic, Rochester

Bradley F. Boeve; Mayo Clinic Rochester

Adam L. Boxer; University of California, San Francisco

John Kornak; University of California, San Francisco

Bruce L. Miller; University of California, San Francisco

William W. Seeley; University of California, San Francisco

Maria-Luisa Gorno-Tempini; University of California, San Francisco

Scott McGinnis; University of California, San Francisco

Maria Luisa Mandelli; University of California, San Francisco

3 MEMENTO Cohort Study Group coinvestigators are listed at https://cdn-links.lww.com/permalink/wnl/b/wnl_2021_06_21_dufouil_1_sdc1.pdf

4 The SOCRATES investigators included the following individuals:

NGUYEN Mathilde, VILLAIN Nicolas, PETROVIC Sonja, VALABREGUE Romain, BONIFACE Hugo, GAURAV Rahul, SUZANNE François, LEJEUNE François-Xavier, REBBAH Sana, KAS Aurélie, HABERT Marie-Odile, PYATIGORSKAYA Nadya

# Abstract

Neurodegenerative diseases such as Alzheimer’s disease (AD) and frontotemporal dementia (FTD) exhibit substantial biological and clinical heterogeneity, complicating diagnosis, subtype characterization, and prediction of disease progression.

We introduce PatientSpace, a multimodal graph-based latent representation framework designed to model neurodegenerative disease heterogeneity using T1-weighted MRI and FDG-PET. PatientSpace is built upon a structured variational autoencoder that integrates multimodal neuroimaging features while organizing patients within a latent space constrained by age, diagnosis, and a consistency regularization term encouraging similarity between neuroimaging phenotypes. This design enables the construction of an interpretable patient graph in which neighborhood relationships reflect biological similarity.

Applied to cohorts of cognitively normal individuals, AD, and FTD patients, PatientSpace revealed multiple disease clusters associated with distinct neuroimaging patterns and clinical severity. Diagnostic classification achieved performance comparable to state-of-the-art deep learning models, while graph-based neighborhood inference enabled prediction of structural volumes, metabolic activity, and cognitive severity. Projection of mild cognitive impairment (MCI) subjects from an independent cohort further showed that cluster membership was associated with differential risks of dementia conversion and distinct longitudinal trajectories.

Together, these results demonstrate that PatientSpace provides an interpretable framework linking multimodal neuroimaging representations to disease subtypes, patient-level characterization, and progression modeling in neurodegenerative disorders.

# 1. Introduction

Neurodegenerative diseases such as Alzheimer’s disease (AD) and frontotemporal lobar degeneration (FTD) exhibit substantial heterogeneity in clinical presentation, neuroimaging patterns, and rates of progression (Ferreira et al., 2020; Poulakis et al., 2022). Rather than representing discrete diagnostic entities, these disorders evolve as continuous, multidimensional processes shaped by biological variability, age, and disease stage (Koedam et al., 2010; Ossenkoppele et al., 2015a; Vanhoutte et al., 2020). Capturing this complexity remains a major challenge for neuroimaging, particularly when the goal extends beyond diagnosis to understanding individual trajectories and inter-patient variability (Poulakis et al., 2022).

Structural MRI and FDG-PET play a central role in the in vivo characterization of neurodegeneration. MRI reflects cumulative neurodegenerative burden through patterns of cortical and subcortical atrophy, while FDG-PET reveals earlier synaptic dysfunction and metabolic impairment (Del Sole et al., 2017). Both modalities have been used to describe disease-specific and subtype-specific patterns in AD and FTD (Ferreira et al., 2020; Ossenkoppele et al., 2015b; Peet et al., 2021). However, many studies still rely on predefined regions of interest or group-level statistical analyses, which may obscure subtle spatial patterns and offer limited support for interpretation at the level of an individual patient (Ferreira et al., 2020; Peet et al., 2021).

Recent advances in artificial intelligence have enabled whole-brain analyses capable of capturing complex neuroimaging patterns without relying on handcrafted features. Deep learning approaches have demonstrated strong performance in distinguishing AD, FTD, and cognitively normal individuals using MRI or FDG-PET data (Nguyen et al., 2023; Rogeau et al., 2024). Despite these successes, most models remain focused on categorical classification and provide limited interpretability. In clinical practice, diagnostic reasoning often involves comparing a patient with similar cases rather than relying solely on a predicted label (Koenig et al., 2018; Musa et al., 2020). Clinically useful computational models should therefore support patient-level reasoning, enabling clinicians to contextualize individual neuroimaging patterns to comparable subjects.

Latent representation learning provides a promising alternative by embedding high-dimensional neuroimaging data into continuous spaces that capture biologically meaningful variability. Previous studies have used latent embeddings and clustering to identify disease subtypes or characterize disease severity, particularly in AD (Kang et al., 2024; Manouvriez et al., 2025; Park et al., 2017). However, these approaches are typically unimodal and often focus primarily on population-level subtyping rather than patient-to-patient similarity reasoning. As a result, they provide limited support for individualized interpretation or longitudinal trajectory analysis (Kang et al., 2024; Park et al., 2017).

In this work, we propose PatientSpace, a multimodal representation framework designed to model the geometry of neurodegenerative phenotypes across patients. PatientSpace integrates structural MRI and FDG-PET within a structured variational autoencoder (Kingma and Welling, 2019) to learn a multimodal latent representation capturing both shared and modality-specific information. The latent space is organized through auxiliary supervision based on diagnosis and age while preserving neuroimaging-driven similarity between subjects (Ilse et al., 2020; Sinha and Dieng, 2022). Multimodal feature interactions are facilitated using modality-transfer modules that allow information exchange between imaging streams (Vaezi Joze et al., 2020).

After model training, each subject is represented by a posterior distribution in the learned multimodal latent space. We then construct PatientSpace, a probabilistic subject-similarity graph in which nodes correspond to subjects and edges encode similarity between their latent representations. This graph provides an interpretable representation of the population structure, enabling both population-level analyses such as clustering of neurodegenerative phenotypes and individual-level inference through neighborhood relationships.

Using this framework, we first evaluate diagnostic performance through internal and external classification experiments. We then characterize the global topology of PatientSpace by identifying clusters and describing their associated patterns of atrophy and hypometabolism. Next, we examine individual-level interpretability by projecting unseen subjects into the graph and estimating imaging and cognitive measures from their local neighborhoods. Finally, we apply PatientSpace to an independent longitudinal cohort of individuals with mild cognitive impairment (MCI) to investigate baseline heterogeneity, risk of conversion to dementia, and trajectories of progression over time.

# 2. Materials and methods

## 2.1. Participants for training and validation

AD, FTD and healthy subjects were compiled from both public and local private databases. The dataset was obtained from publicly available databases: the Alzheimer’s Disease NeuroImaging Initiative (ADNI, https://adni.loni.usc.edu/), Longitudinal Frontotemporal Lobar Degeneration Study (NIFD, http://memory.ucsf.edu/research/studies/nifd) and local private databases from Lille University Hospital.

The ADNI participants included individuals from the ADNI1, ADNI2, ADNIGO and ADNI3 protocols. Participants were required to have both 3D T1w MRI and $^{18}$FDG-PET scans obtained during the same session and must be diagnosed as either CN or AD.

Similarly, NIFD participants were required to have both T1w MRI and $^{18}$FDG-PET scans obtained during the same session and must be diagnosed as either CN or FTD.

The Lille University Hospital dataset included participants diagnosed with either AD or FTD, all of whom were followed at the Lille Memory Center between 2010 and 2020. AD participants were selected based on the availability of both 3D T1w MRI and $^{18}$F-FDG PET scans acquired within a 6-month interval, as well as a probable AD diagnosis according to the NINCDS/ADRDA criteria (McKhann et al., 1984), consistent with those used in the ADNI cohort. FTD subjects were included based on a probable FTD diagnosis according to the Rascovsky criteria (Rascovsky et al., 2011) for the behavioral variant and Gorno-Tempini (Gorno-Tempini et al., 2011) for the primary progressive aphasia variant as in the NIFD cohort. No restriction on the MMSE score at the time of imaging was considered. Each patient underwent a brain PET scan during the first year of follow-up as part of the diagnostic work-up, given that frontal or anterior temporal hypometabolism is a diagnostic criterion for probable FTD (Rascovsky et al., 2011). Additional MRI or FDG-PET scans acquired later during follow-up, for research participation, therapeutic monitoring, or to assess the progression of brain atrophy, were also included. T1w MRI and $^{18}$FDG-PET sequences are described in supplementary materials (section 1.1). The original studies received ethical approval from the participating institutions, and informed consent was obtained from all participants. The Lille University Hospital cohort was approved by the institutional research committee (MR004-DEC25-273 and MR004-DEC25-151). Data from the ADNI and NIFD cohorts were obtained through the official LONI Image and Data Archive data-sharing process.

Subject demographics are summarized in Table 1. Age was significantly higher in CN subjects, whereas differences between AD and FTD were not significant across all datasets. Sex distribution showed no significant differences in the training and validation sets, but a significant difference was observed between AD and FTD groups in the test set. MMSE scores differed significantly across all datasets, with CN subjects scoring the highest, followed by FTD, and then AD.

| | CN | AD | FTD | p-value |
|---|---|---|---|---|
| **Train set** | | | | |
| Number of patients | 155 | 293 | 84 | |
| Number of scans | 336 | 504 | 106 | |
| Age, years | 74.20 ± 7.76 | 68.31 ± 10.33 | 65.81 ± 9.19 | **< 0.001**<br>**AD < CN**<br>**FTD < CN** |
| Female, n (%) | 169 (50%) | 270 (54%) | 45 (43%) | 0.11 |
| MMSE | 29 (28 - 30) | 20 (15 - 23) | 25 (21 - 27) | **< 0.001**<br>**AD < FTD < CN** |
| **Validation set** | | | | |
| Number of patients | 48 | 88 | 24 | |
| Number of scans | 89 | 155 | 39 | |
| Age, years | 73.64 ± 6.77 | 67.68 ± 8.97 | 68.22 ± 7.06 | **< 0.001**<br>**AD < CN**<br>**FTD < CN** |
| Female, n (%) | 41 (46%) | 58 (37%) | 15 (38%) | 0.40 |
| MMSE | 30 (29-30) | 20 (16 - 23) | 25 (22 - 28) | **< 0.001**<br>**AD < FTD < CN** |
| **Test set** | | | | |
| Number of patients | 47 | 87 | 26 | |
| Number of scans | 97 | 150 | 46 | |
| Age, years | 74.14 ± 6.47 | 68.18 ± 9.34 | 68.76 ± 7.34 | **< 0.001**<br>**AD < CN**<br>**FTD < CN** |
| Female, n (%) | 60 (62%) | 68 (45%) | 11 (24%) | **0.03** |
| MMSE | 29 (29 - 30) | 21 (16 - 24) | 24 (17 - 27) | **< 0.001**<br>**AD < FTD < CN** |
| **External dataset – SOCRATES cohort** | | | | |
| Number of patients | 19 | 20 | 20 | |
| Number of scans | 19 | 20 | 20 | |
| Age, years | 65.45 ± 9.16 | 69.42 ± 7.66 | 65.14 ± 9.78 | 0.07 |
| Female, n (%) | 9 (47%) | 9 (45%) | 9 (45%) | 0.9 |
| MMSE | - | 20 (15 - 23) | 24 (21 - 27) | **< 0.001**<br>**AD < FTD < CN** |

**Table 1.** Demographic and clinical characteristics of the overall dataset.
Age is reported as mean ± standard deviation, female as number (proportion), and MMSE as median with interquartile range (Q1–Q3). Statistical comparisons were performed using Kruskal-Wallis tests for age and MMSE, and a chi-squared test for sex. A p-value of $p \leq 0.05$ was considered statistically significant.

## 2.2. Image preprocessing

T1w images were preprocessed as follows : (i) bias field correction with N4ITK(Tustison et al., 2010) ; (ii) skull stripping with SynthStrip (Hoopes et al., 2022) ; (iii) affine registration to the 1mm$^3$ MNI space with Advanced Normalization tools (ANTs) (Avants et al., 2011); (iv) cropping to 160 x 192 x 160 voxels, and (v) brain signal z-score normalization.

FDG-PET images were preprocessed as follows: (i) if not already averaged, dynamic images were averaged with FreeSurfer (https://surfer.nmr.mgh.harvard.edu/), (ii) skull stripping with SynthStrip, (iii) linear registration to T1w MRI with ANTs, (iv) affine registration to the 1 mm$^3$ MNI space using T1w to MNI transformation, (v) cropping to 160 x 192 x 160 voxels, and (v) brain signal z-score normalization.

The dataset contained 1,522 preprocessed pairs of FDG-PET and 3D T1w scans.

## 2.3. Learning a structured latent space

### 2.3.1. Adapted multimodal VAE

We developed a multimodal variational autoencoder (VAE) to learn a structured latent representation of neuroimaging data from T1w MRI and FDG-PET scans. The model extends the Domain Invariant Variational Autoencoder (DIVA) framework (Ilse et al., 2020) and incorporates consistency regularization (Sinha and Dieng, 2022) to improve robustness of the learned representations.

The model learns three complementary latent variables : (i) a multimodal latent representation $z_{MM}$ capturing information shared between MRI and PET ; and (ii) two modality-specific latent representation $z_{MRI}$ and $z_{PET}$.

This decomposition enables the model to represent both shared neurodegenerative patterns and modality-specific imaging information.

The network architecture is illustrated in Figure 1. The model comprises three encoder branches and two modality-specific decoders.

First, MRI and PET images are processed through modality-specific encoders. Each unimodal encoder consists of six sequential stages. The first stage comprises a 3D convolution followed by a residual block. Each residual block includes a 3D convolution, Group Normalization (Wu and He, 2018)—ensuring stable training with small batch sizes—and a ReLU activation. The next four stages perform spatial downsampling using stride-2 convolutions, reducing the spatial resolution by a factor of 2 while doubling the number of feature channels, each followed by a ReLU activation and a residual block. The final stage consists of a stride-2 convolution and ReLU activation, followed by two consecutive residual blocks.

The multimodal encoder follows a similar structure in its early stages, where MRI and PET are processed independently, with the first three stages identical to the unimodal configuration. In the final three stages, the MRI and PET encoders are coupled through Multimodal Transfer Modules (MMTM) (Vaezi Joze et al., 2020). These modules leverage squeeze-and-excitation mechanisms to share global contextual information and recalibrate channel-wise features across modalities. Following the original MMTM design, they are applied only in the last three stages to enable progressive cross-modal feature integration. Each of these stages consists of an MMTM, a stride-2 convolution, a ReLU activation, and a residual block. In the final stage, a single residual block is applied. The resulting modality-specific features are then fused through channel-wise concatenation and processed by a residual convolutional block that reduces the number of channels by a factor of 2, forming the multimodal encoder and producing the parameters of the shared latent distribution $\boldsymbol{q(z_{MM} \mid x)}$.

For each latent variable $z$, the encoder predicts the parameters of Gaussian distribution (Eq. 1) :

$$q(z \mid x) = \mathcal{N}(\mu(x), \sigma^2(x)) \qquad \text{Eq. 1}$$

Latent samples are obtained using the reparameterization trick (Kingma and Welling, 2019) (Eq. 2) :

$$z = \mu + \sigma \odot \epsilon, \epsilon \sim \mathcal{N}(0, I) \qquad \text{Eq. 2}$$

Reconstruction is performed through two modality-specific decoders. Each decoder receives the multimodal latent representation together with its corresponding modality-specific latent variable ($z_{MM}$ *with* $z_{MRI}$ or $z_{PET}$). The decoder architectures mirror the encoder structure and consist of trilinear upsampling followed by 3D convolutional residual blocks. The final reconstruction layer uses a 1 x 1 x 1 convolution.

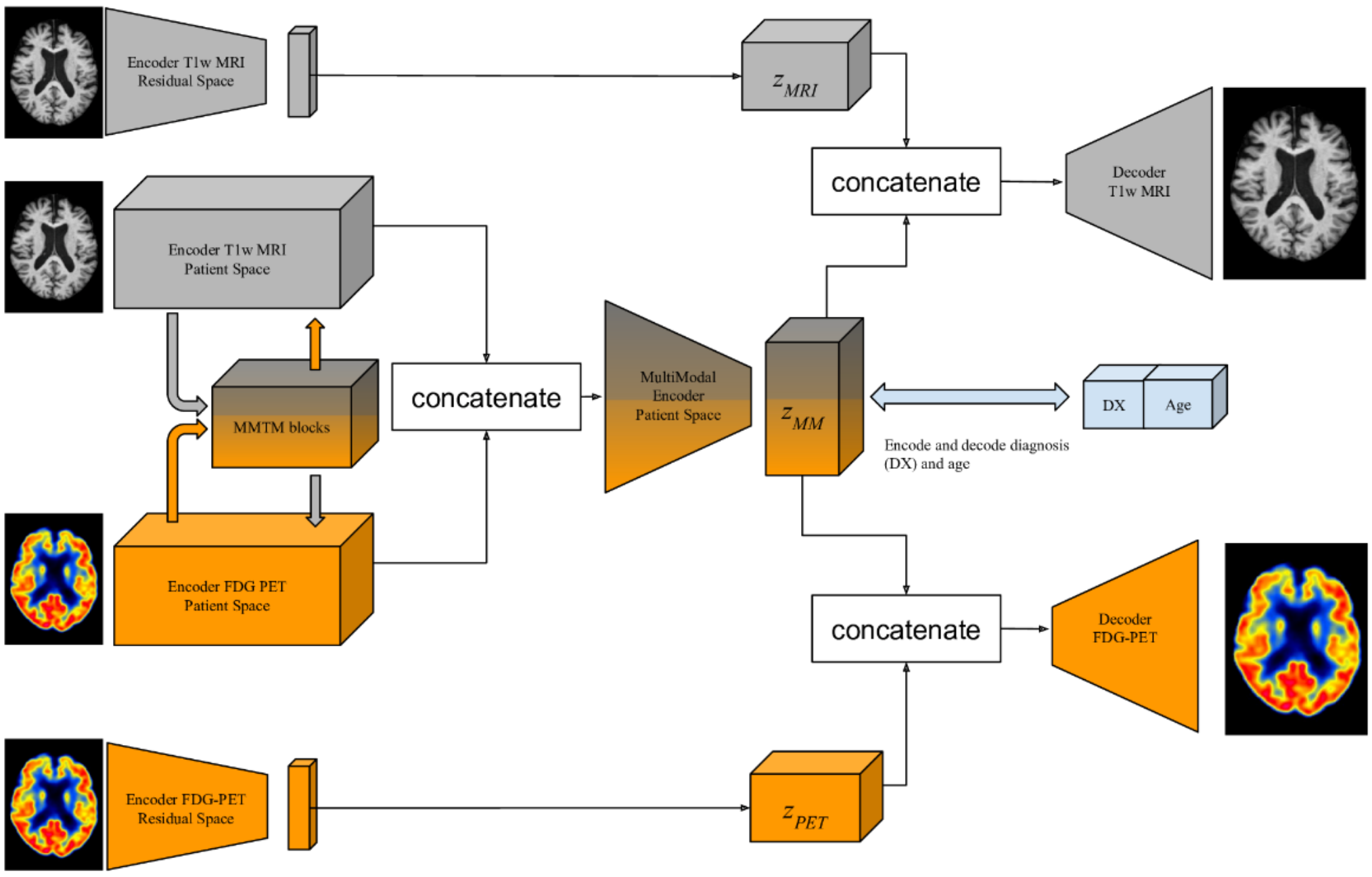

**Figure 1.** Network architecture. The model includes four encoders : two residual unimodal encoders that encode residual unimodal latent representations ($z_{MRI}$ and $z_{PET}$) and two unimodal encoders enhanced by MMTM blocks. The outputs from the MMTM-driven encoders are concatenated and encoded into a shared multimodal latent space ($z_{MM}$). This multimodal representation, conditioned on age and diagnosis, is used along with the unimodal latent spaces to decode each modality separately.

### 2.3.2. Structuring the latent space

To encourage clinically meaningful organization of the multimodal latent space $z_{MM}$, three complementary objectives were introduced during training : diagnostic supervision, age prediction, and representation consistency.

These objectives shape the geometry of the latent space while preserving neuroimaging-driven similarity between subjects.

**Diagnostic supervision.** A diagnostic classification head was attached to the multimodal latent representation $z_{MM}$. This head predicts diagnostic labels (cognitively normal, AD, or FTD) using a softmax classifier.

The diagnostic loss was defined as a weighted cross-entropy (Eq. 3) :

$$L_{DX}(x) = -\sum_{D} \alpha_D \, \mathbf{1}(D_x = D)\log(p_D) \qquad \text{Eq. 3}$$

where $D_x$ denotes the true diagnosis of subject $x$, $p_D$ the predicted probability for diagnosis $D$ and $\alpha_D$ class-specific weights used to compensate for class imbalance.

This objective encourages subjects with similar diagnoses to occupy nearby regions in the latent space.

**Age supervision.** To capture continuous variability associated with aging, an age regression head was applied to the multimodal latent representation.

The age prediction loss was defined as a mean squared error (Eq. 4) :

$$L_{age} = (\hat{A}_x - A_x)^2 \qquad \text{Eq. 4}$$

where $A_x$ denotes the chronological age of subject $x$ and $\hat{A}_x$ the predicted age.

This objective encourages the latent space to encode age-related variability in neuroimaging patterns, which is known to interact with neurodegenerative processes.

**Representation consistency.** To improve robustness of the learned representation, we introduced a consistency regularization loss inspired by Sinha and Dieng (Sinha and Dieng, 2022).

For each input image, a randomly augmented version was generated using spatial transformations and Gaussian noise. The multimodal latent representations of the original and augmented images were encouraged to remain similar.

The consistency loss was defined as a symmetrized Kullback–Leibler divergence (Eq.5) :

$$L_{CONS} = \frac{1}{2}\left[D_{KL}(q(z_{MM}^{orig}) \,||\, q(z_{MM}^{aug})) + D_{KL}(q(z_{MM}^{aug}) \,||\, q(z_{MM}^{orig}))\right] \qquad \text{Eq. 5}$$

This regularization promotes augmentation-invariant representations while preserving subject-specific neuroimaging information.

### 2.3.3. Latent space prior

Following the DIVA framework, the prior distribution of the multimodal latent variable was defined as a conditional distribution depending on age and diagnosis (Eq. 6) :

$$p(z_{MM} \mid age, diagnosis) \qquad \text{Eq. 6}$$

This conditional prior encourages the latent representation to capture structured variability associated with demographic and clinical factors.

Importantly, diagnosis and age were used only as auxiliary supervision during training to guide the organization of the latent space. These variables were not used during graph construction, clustering, or downstream analyses.

### 2.3.4. Model training

The training, validation, and test sets were split in a 60%–20%–20% ratio at the subject level (i.e., based on unique participant identifiers) resulting in 946 pairs of scans in the training set, 283 pairs in the validation set, and 293 pairs in the test set. Age, sex, diagnosis, and Mini-Mental State Examination (MMSE) score were recorded for each participant at the time of MRI acquisition (± 6 months).

The model was trained using a multitask learning framework (Caruana, 1993) that jointly optimized image reconstruction and latent space structuring objectives.

The reconstruction loss for MRI and PET images was defined as (Eq. 7) :

$$L_{rec} = || X_{MRI} - \hat{X}_{MRI} ||^2 + || X_{PET} - \hat{X}_{PET} ||^2 \qquad \text{Eq. 7}$$

Latent regularization was enforced through Kullback–Leibler divergence terms (Eq. 8) :

$$L_{KL} = D_{KL}\big(q(z_{MRI}) \,||\, \mathcal{N}(0, I)\big) + D_{KL}\big(q(z_{PET}) \,||\, \mathcal{N}(0, I)\big) + D_{KL}(q(z_{MM}) \,||\, p(z_{MM} \mid age, diagnosis)) \qquad \text{Eq. 8}$$

The variational autoencoder objective was therefore (Eq. 9) :

$$L_{VAE} = L_{rec} + \beta L_{KL} \qquad \text{Eq. 9}$$

where $\beta$ controls the trade-off between reconstruction accuracy and latent regularization.

The final training objective combined the reconstruction loss with the auxiliary supervision tasks (Eq. 10) :

$$L_{total} = \lambda_{VAE} w_{VAE} L_{VAE} + \lambda_{DX} w_{DX} L_{DX} + \lambda_{age} w_{age} L_{age} + \lambda_{CONS} w_{CONS} L_{CONS} \qquad \text{Eq. 10}$$

Task weights $w$ were dynamically adapted during training following the strategy proposed by Liu et al. (Liu et al., 2019), allowing the contribution of each objective to adjust according to its learning dynamics. Task weights $\lambda$ were initialized at the beginning of training and kept constant throughout, except for the consistency term. To encourage the emergence of meaningful latent representations, the classification loss was assigned a higher initial constant weight, following the recommendations of Alemi et al. (Alemi et al., 2018). Specifically, we set $\lambda_{VAE} = 0.01$, $\lambda_{DX} = 300$, $\lambda_{age} = 1$ while $\lambda_{CONS}$ was linearly increased from 0.2 to 2 during the first 10 training epochs and then kept constant at 2 for the remainder of training.

Data augmentation was applied to both MRI and PET images using the MONAI framework (Cardoso et al., 2022). Spatial augmentations included random translations (±10 voxels), rotations (±0.4 radians), and zoom operations (0.9–1.0), while Gaussian noise was added to improve feature robustness (Vincent et al., 2008). MRI and PET images from the same subject underwent identical augmentations to preserve anatomical correspondence.

To avoid introducing artificial symmetry in neurodegenerative patterns, left–right flip augmentations were not used (Whitwell, 2019). The model was trained simultaneously on original and augmented images. Age and diagnosis predictions were computed only on augmented samples to improve generalization and reduce overfitting.

Model selection was performed based on the lowest $L_{total}$ on validation set. During the first 2 epochs, each $w$ was set to 1. We used AdamW optimizer (Loshchilov and Hutter, 2019) with a learning rate of 0.0001 and weight decay of 0.00001.

## 2.4. PatientSpace : Graph-based representation of subjects

After training the multimodal variational autoencoder, each subject $i$ was represented by a posterior distribution $\boldsymbol{q(z_{MM} \mid x)}$ the learned multimodal latent space. PatientSpace was constructed as a probabilistic subject-similarity graph derived from these latent representations.

Formally, PatientSpace is defined as a weighted graph (Eq. 11)

$$G = (V, E, A) \qquad \text{Eq. 11}$$

where $V$ denotes the set of nodes corresponding to subjects, $E$ the set of edges connecting them, and $A \in \mathbb{R}^{n \times n}$ the weighted adjacency matrix describing pairwise similarities.

Each node $v \in V$ represents a subject characterized by its multimodal latent distribution. Similarity between two subjects $i$ and $j$ was quantified using the symmetrized Kullback-Leibler divergence between their latent posterior distributions (Eq. 12) :

$$d(i,j) = \frac{1}{2}\left[D_{KL}(q_i(z_{MM}) \parallel q_j(z_{MM})) + D_{KL}(q_j(z_{MM}) \parallel q_i(z_{MM}))\right] \qquad \text{Eq. 12}$$

This probabilistic dissimilarity measure captures differences between subjects in terms of both latent position and uncertainty.

To obtain a sparse representation of the population structure, each subject was connected to its $k$-nearest neighbors according to this distance metric. Edge weights were defined as normalized inverse distances (Eq. 13) :

$$a_{ij} = d(i,j)^{-1} / \left(\sum_{k \in N(i)} d(i,k)^{-1}\right) \text{ if } j \in N(i) \text{ ; 0 otherwise} \qquad \text{Eq. 13}$$

where $N(i)$ denotes the set of $k$-nearest neighbors of subject $i$.

Importantly, PatientSpace was constructed after model training and does not influence the learning process. All graph construction, clustering, and neighborhood-based analyses were performed without using diagnostic labels or age.

The PatientSpace graph enables two complementary analyses : (i) Population-level analyses, such as clustering of subjects to identify neurodegenerative phenotypes characterized by distinct patterns of atrophy and hypometabolism. (ii) Individual-level inference, in which clinical and imaging variables for unseen subjects can be estimated from their local neighborhoods within the graph.

By combining multimodal representation learning with probabilistic similarity modeling, PatientSpace provides an interpretable representation that captures the structure of neurodegenerative phenotypes across patients.

## 2.5. Experiments

### 2.5.1. Structure of PatientSpace at the group level

To investigate the global topology of PatientSpace, we identified clusters within the graph representation of patients. PatientSpace was clustered using agglomerative clustering with Ward’s criterion while preserving the graph structure. Clusters were characterized based on : (i) the number of CN, AD, and FTD subjects, (ii) demographic variables (age and sex distribution), (iii) imaging and clinical measures including brain volumes, standard uptake value ratio (SUVR), and MMSE scores adjusted for age and sex.

Statistical comparisons between clusters were performed using the chi-squared test for categorical variables and the Kruskal–Wallis test for continuous variables. P-values were corrected for multiple comparisons using the false discovery rate (BH-FDR) (Benjamini and Hochberg, 1995).

To further characterize disease-related patterns across clusters, atrophy and metabolism profiles were compared using a voxel-based morphometry (VBM) analysis (supplementary data section 1.4).

### 2.5.2. Classification and prediction at individual level

PatientSpace was also examined at the individual level by evaluating its ability to predict imaging biomarkers, cognitive scores, and clinical diagnosis for unseen subjects.

**Diagnostic classification.** To assess the diagnostic performance of the proposed framework, we compared three diagnostic inference strategies on the internal test set: (i) VAE classifier head, directly predicting diagnosis from the latent representation ; (ii) deep learning baselines : PET-CNN, a PET-based classifier (Rogeau et al., 2024), and AssemblyNet-AD-FTD, a T1w-based classifier (Nguyen et al., 2023); (iii) Graph-based diagnosis inference, using the structure of PatientSpace.

For the graph-based approach, each unseen subject $i$ was first projected into PatientSpace using their 3D T1w MRI and FDG-PET scans. The probability of assigning diagnosis $D$ was computed by aggregating the diagnoses of neighboring patients weighted by the graph edges (Eq. 14) :

$$\arg\max_{D} P\left(D_{x_i} = D\right) = \sum_{j=1}^{n} a_{ij} 1\left(D_{x_j} = D\right) \qquad \text{Eq. 14}$$

where $D_{x_j}$ denotes the diagnosis of neighboring subject $v_j$, and $a_{ij}$ represents the weight of the edge connecting subject $i$ to subject $j$.

Multiclass classification was first performed across diagnostic categories (CN, AD, and FTD). Binary classification between cognitively normal (CN) subjects and dementia (DEM) was then derived from the multiclass predictions in order to investigate misclassification patterns.

Balanced accuracy was used to evaluate diagnostic classification performance.

Finally, the SOCRATES dataset (approval number 2017-A00066-47; supplementary data section 1.2) was used to evaluate the VAE classifier head and graph-based diagnosis on an external cohort.

**Imaging biomarker prediction.** Brain volumes and SUVR values were predicted using the structure of PatientSpace. For each unseen subject $i$, the subject was projected into the graph using their 3D T1w MRI and FDG-PET scans, and predictions were derived by aggregating information from neighboring patients.

Graph edges served as weights to aggregate neighboring information. The estimated value $\hat{y}_i$ was computed as the weighted average of measurements $y_j$ from neighboring subjects (Eq. 15) :

$$\hat{y}_i = \sum_{j=1}^{n} a_{ij} \, y_j \qquad \text{Eq. 15}$$

Predictions focused on regions of interest associated with AD and FTD, including the temporal pole, hippocampus, parahippocampal gyrus, entorhinal cortex, inferior/middle/superior temporal gyri, insula, precuneus, cingulate cortex, inferior/middle/superior frontal gyri, and angular gyrus (Fennema-Notestine et al., 2009; Whitwell, 2019). Global gray matter (GM), white matter (WM), and cerebrospinal fluid (CSF) volumes were also included.

Brain volumes were extracted using AssemblyNet (Coupé et al., 2020) and normalized by intracranial volume. SUVR values were calculated by dividing regional SUV by total SUV.

Prediction performance was assessed using Pearson’s correlation coefficient between true and predicted values, interpreted as weak ($r < 0.3$), moderate ($0.3 \leq r < 0.6$), and strong ($r \geq 0.6$) correlations (Akoglu, 2018).

**Disease severity prediction.** MMSE scores were predicted using the same graph-based aggregation framework. For each unseen subject $i$, the probability of being assigned an MMSE score $m$ was estimated as (Eq. 16) :

$$\arg\max_{m} P\left(\widehat{MMSE}_i = m\right) = \sum_{j=1}^{n} a_{i,j} 1\left(MMSE_j = m\right) \qquad \text{Eq. 16}$$

Due to the highly imbalanced distribution of MMSE values, predictions were grouped into clinically meaningful dementia stages consistent with ADNI: no or questionable dementia (MMSE 27-30), mild dementia (MMSE 20-26), moderate dementia (MMSE 10-19), and severe dementia (MMSE < 10) (Perneczky et al., 2006). Performance was evaluated using balanced accuracy and ordinal regression metrics including MAE and RMSE optimized for imbalanced data (Baccianella et al., 2009).

**Clinical similarity.** We further evaluate the clinical relevance of PatientSpace using MMSE as an external clinical variable not directly used in constructing the latent graph. For each unseen subject $i$, we compute the root mean squared error (RMSE) between $i$ and its nearest neighbors in the graph. As a baseline, we construct a random pairing by matching each subject $i$ with a randomly selected subject from PatientSpace, and compute the corresponding MMSE RMSE. We then compare the distributions of MMSE differences between nearest-neighbor pairs and random pairs. Statistical significance is assessed using a one-sided Wilcoxon signed-rank test, testing the hypothesis that nearest neighbors exhibit smaller MMSE differences than random pairs ($\text{RMSE}_{\text{neighbors}} < \text{RMSE}_{\text{random}}$).

### 2.5.3. MCI progression analysis in PatientSpace

Finally, we evaluated the ability of PatientSpace to characterize disease progression in subjects with mild cognitive impairment (MCI). We used the MEMENTO dataset (approval number 2010 A01394 35), a multicenter cohort including individuals with MCI independent of the underlying disease etiology (AD, FTD, or other causes). A detailed description of the study population is provided in supplementary data section 1.3.

Only MCI subjects with both MRI and FDG-PET scans available at baseline were projected into PatientSpace using their first imaging session. Each subject $i$ was assigned to the most likely cluster $c$ using (Eq. 17) :

$$\arg\max_{c} P\left(\widehat{CLUSTER}_i = c\right) = \sum_{j=1}^{n} a_{i,j} 1\left(CLUSTER_j = c\right) \qquad \text{Eq. 17}$$

Kaplan–Meier survival analysis was then used to investigate the risk of conversion to dementia across clusters. In this analysis, the event was defined as conversion to dementia, and non-converting subjects were censored at their last follow-up. Statistical differences between survival curves were assessed using pairwise log-rank tests with FDR correction for multiple comparisons. To ensure robust statistical testing, only clusters containing more than ten subjects were retained.

Finally, longitudinal trajectories of MCI converters were analyzed by constructing a transition matrix. At each follow-up time point where both MRI and FDG-PET data were available, cluster membership was reassigned using Eq. 17.

## 2.6. Ablation studies

We trained five model variants to evaluate the contribution of each component of the framework. These included two unimodal models (MRI-only and PET-only) and three multimodal variants in which specific training constraints were removed : (i) the conditional prior, (ii) age supervision ($\lambda_{age} = 0$), (iii) consistency regularization ($\lambda_{CONS} = 0$), and (iv) diagnostic supervision ($\lambda_{DX} = 0$). All other architectural and optimization settings were unchanged, and the same subject-level train/validation/test splits were used across all experiments. These comparisons enabled us to disentangle the respective contributions of supervision, the conditioned prior, and neuroimaging-driven consistency constraints in shaping the learned latent representation.

To further evaluate the robustness of the learned PatientSpace representation, we assessed cluster stability using a bootstrapping procedure applied during PatientSpace construction. We generated 1,000 bootstrap datasets by randomly sampling 80% of the original subjects without replacement. Two bootstrapping strategies were evaluated as part of the ablation study : (i) uniform sampling, where subjects were randomly drawn from the full dataset ; (ii) stratified sampling, where 80% of subjects from each diagnostic category were sampled to preserve the class distribution. For each bootstrap replicate, PatientSpace was reconstructed and clustering was recomputed. Cluster stability across replicates was quantified using the Adjusted Rand Index (ARI) and the Adjusted Mutual Information (AMI). Finally, the resulting cluster assignments were analyzed using VBM to assess whether the clusters remained associated with consistent neuroanatomical patterns.

## 2.7. Data and code availability

The code, along with the pre-computed PatientSpace representations, is available on GitHub at : https://github.com/dmanou/PatientSpace. Data from the Lille and SOCRATES cohorts are not publicly available due to data sensitivity and privacy regulations. The ADNI and NIFD datasets are publicly accessible through their respective data sharing platforms. The MEMENTO anonymized data will be shared by request from any qualified investigator for the sole purpose of replicating procedures and results presented in the article and as long as data transfer is in agreement with EU legislation on the general data protection regulation.

# 3. Results

## 3.1. Structure of PatientSpace

### 3.1.1. PatientSpace clusters

Figure 2 illustrates the PatientSpace graph constructed from training subjects. The number of neighbors was set to $k = 13$, corresponding to the value that maximized classification performance while maintaining graph connectivity, as shown in the k-nearest neighbor sensitivity analysis (supplementary data Figure A1). The representation revealed ten clusters : three CN clusters, two FTD clusters, and five AD clusters.

Cluster characteristics are reported in Table 2. The clusters differed in age distribution and clinical severity. AD clusters showed heterogeneous age ranges and MMSE scores. AD#1 and AD#2 exhibited the lowest MMSE values, suggesting more advanced disease stages, while AD#5 displayed relatively preserved cognition. FTD clusters showed similar sex distributions, whereas AD clusters varied in their proportion of female subjects, with AD#1 containing the highest proportion.

Connectivity patterns also revealed relationships between disease groups. FTD subjects showed stronger connections with AD clusters—particularly AD#3 and AD#4—while interactions with CN clusters were limited. In contrast, CN subjects exhibited greater similarity with AD#1–AD#3 clusters. Notably, the AD#5 cluster appeared relatively isolated from both CN and FTD clusters.

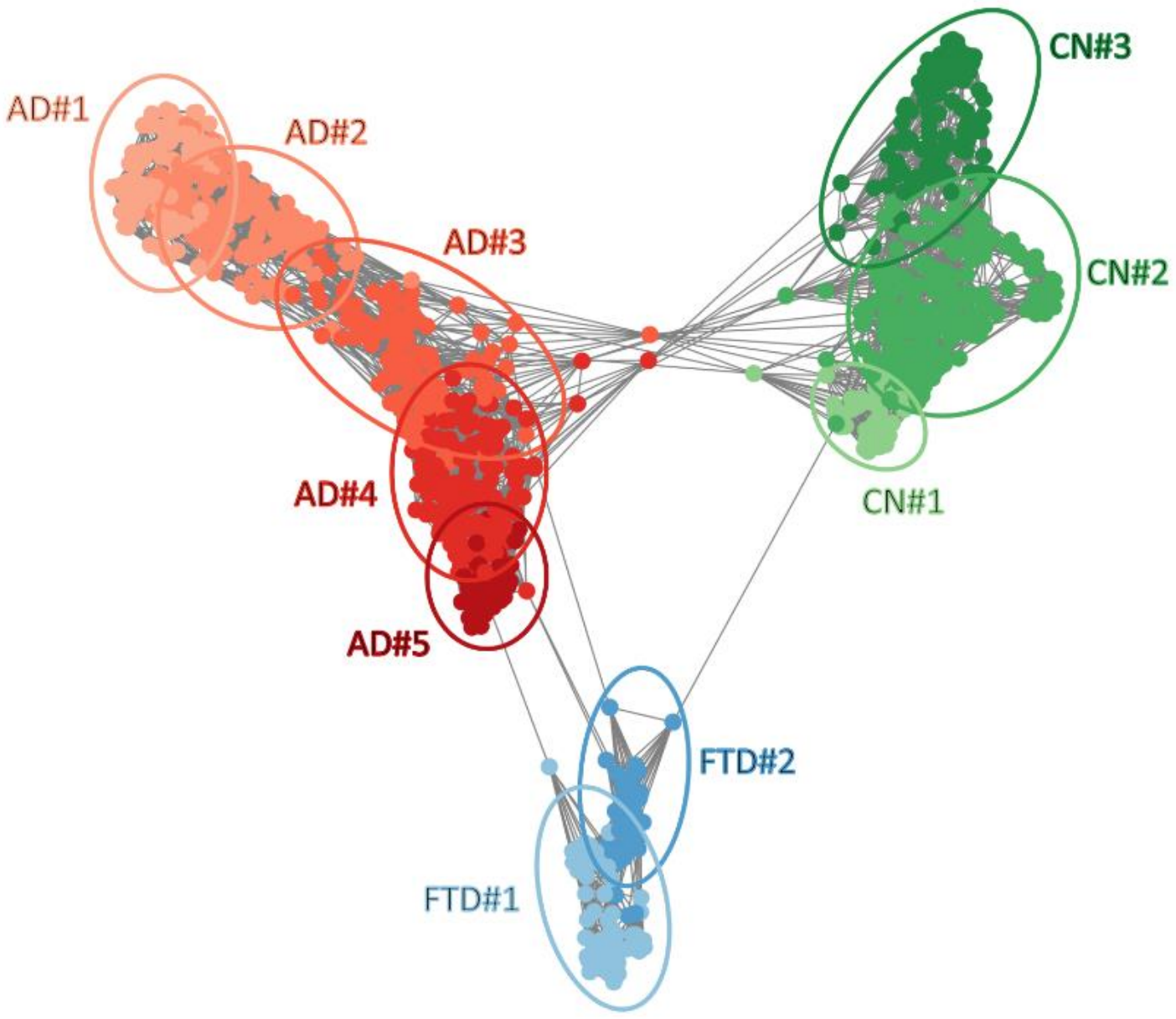

**Figure 2.** PatientSpace graph

Each node represents a subject from the training set, and each edge indicates a binary connection between subjects deemed similar in the latent space (1 if $a_{ij} > 0$ ; 0 elsewhere). AD subjects are in red, FTD in blue and CN in green. Extracted clusters obtained through agglomerative clustering are circled and named. Node color brightness reflects patient age, with lighter colors indicating younger subjects and darker colors indicating older subjects.

| | **Number of subjects, n** | **Age, years** | **Female, n (%)** | **MMSE** |
|---|---|---|---|---|
| **AD#1** | 85 | 56.07 ± 3.95 | 64 (75%) | 15 (9 - 19) |
| **AD#2** | 125 | 61.22 ± 4.29 | 65 (52%) | 16 (11 - 20) |
| **AD#3** | 111 | 68.66 ± 6.00 | 59 (53%) | 21 (18 - 23) |
| **AD#4** | 143 | 76.74 ± 4.29 | 71 (50%) | 23 (20 - 25) |
| **AD#5** | 40 | 85.37 ± 3.83 | 11 (27%) | 22 (20 - 24) |
| **FTD#1** | 60 | 61.61 ± 7.25 | 23 (38%) | 25 (20 - 27) |
| **FTD#2** | 46 | 71.29 ± 8.59 | 22 (47%) | 25 (21 - 28) |
| **CN#1** | 98 | 62.63 ± 7.19 | 23 (60%) | 30 (29 - 30) |
| **CN#2** | 200 | 72.95 ± 5.11 | 106 (53%) | 29 (28 - 30) |
| **CN#3** | 38 | 81.25 ± 5.34 | 40 (41%) | 29 (28 - 30) |

**Table 2.** Cluster characteristics

Age is reported as mean ± standard deviation, female as number (proportion), and MMSE as median with interquartile range (Q1–Q3).

### 3.1.2. Cluster-specific patterns of atrophy and hypometabolism

Voxel-based morphometry and metabolism analyses revealed distinct neurodegenerative patterns across clusters (Figure 3).

AD#1–AD#4 clusters exhibited classical AD signatures characterized by hypometabolism in temporal regions and the precuneus, along with atrophy in medial temporal structures including the hippocampus. While these clusters shared similar spatial patterns, hypometabolism was more pronounced in AD#1 and AD#2. Interestingly, hippocampal hypometabolism was absent in these clusters. AD#2 also showed stronger posterior involvement. In contrast, the AD#5 cluster showed minimal atrophy and only limited hypometabolism localized to the left temporal lobe.

FTD clusters displayed distinct patterns. FTD#1 showed typical frontal hypometabolism and atrophy in frontal and anterior temporal regions, whereas FTD#2 showed limited frontal hypometabolism and atrophy predominantly in temporal and insular regions.

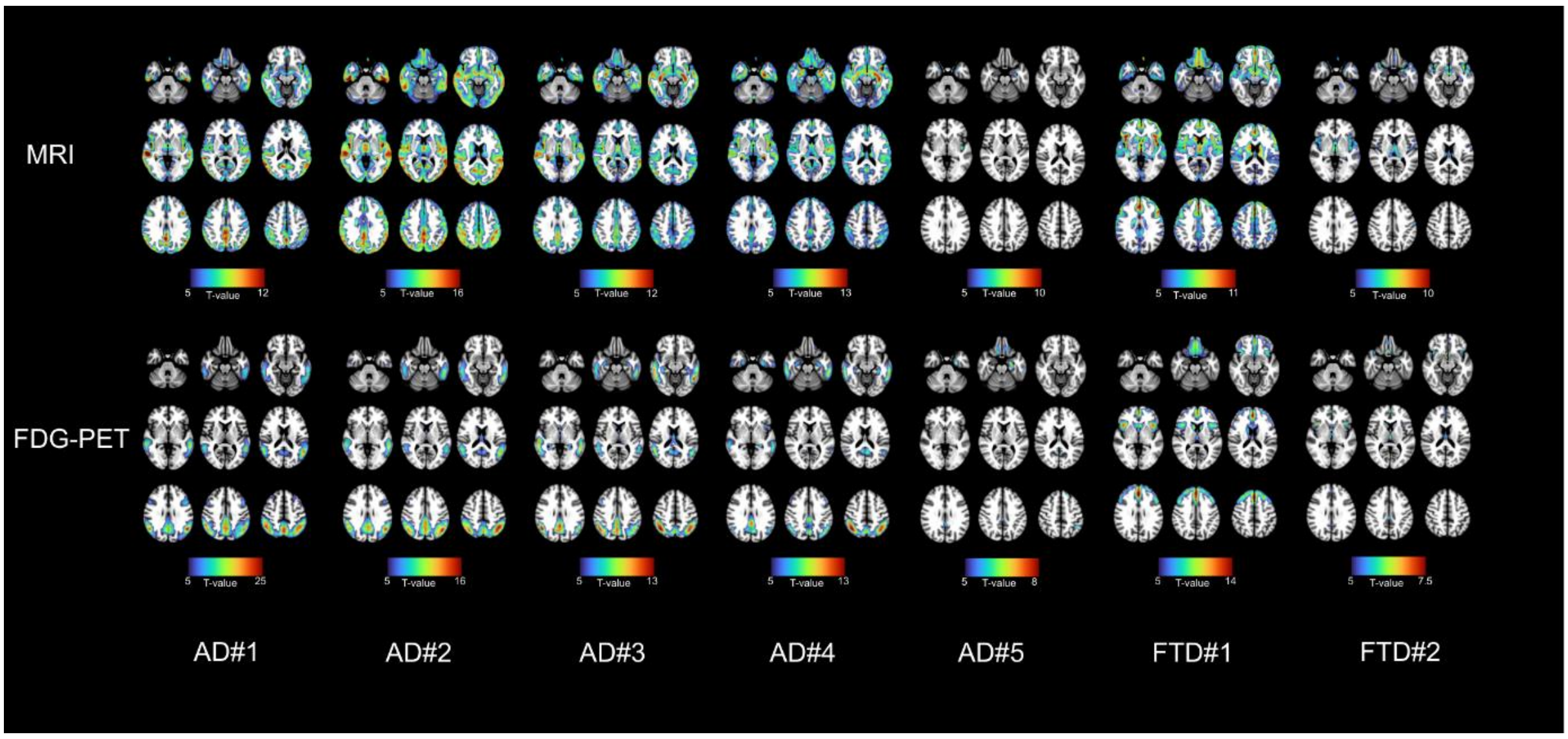

**Figure 3.** Atrophy and hypometabolism across dementia clusters.
Rows represent imaging modalities, while columns correspond to neurodegenerative clusters. $p < 0.05$ corrected for multiple comparisons.

### 3.1.3. Cluster stability

Cluster robustness was evaluated using a bootstrapping procedure applied during PatientSpace construction (Supplementary Figures A2–A3). Across 1,000 bootstrap replicates generated from 80% subsamples of the dataset, clustering solutions remained highly consistent with the original partition. Stability metrics showed moderate to high agreement, with Adjusted Rand Index (ARI) values typically ranging between 0.57 and 0.66 and comparable Adjusted Mutual Information (AMI) values. Importantly, despite variability in cluster boundaries across bootstrap realizations, the global organization of the PatientSpace was preserved, with consistent separation of CN, AD, and FTD-related regions of the graph. Furthermore, voxel-based morphometry analyses revealed that the neuroimaging patterns associated with each cluster remained stable across bootstrap solutions (supplementary data Figure A4).

## 3.2. Individual-level classification and predictions

### 3.2.1. Diagnostic classification

**Internal test set.**

Diagnostic classification performance on the internal test set is summarized in Table 3. Both the VAE-classifier and the PatientSpace graph-based inference achieved strong performance overall and were competitive with state-of-the-art approaches.

In the binary CN versus dementia (DEM) classification, the VAE-classifier achieved the highest AUC (0.992), followed closely by PET-CNN (0.988) and PatientSpace (0.977). Both the VAE-classifier and PatientSpace showed very high specificity (0.990), outperforming PET-CNN and AssemblyNet-AD-FTD in this metric. Sensitivity for dementia detection was slightly higher for PET-CNN (0.954), while both proposed approaches achieved comparable sensitivity levels.

In the multiclass classification task (CN vs AD vs FTD), the VAE-classifier achieved a balanced accuracy of 0.864, outperforming AssemblyNet-AD-FTD (0.823) but slightly below PET-CNN (0.879), which obtained the best performance. The PatientSpace graph-based inference produced comparable class-wise performance, with AUC values close to those obtained with the VAE-classifier. Both approaches showed similar sensitivity for AD detection (0.907) and very high specificity for FTD (0.988). However, as observed in previous studies, sensitivity for FTD classification remained lower than for the other classes.

Overall, these results indicate that diagnostic information is effectively captured both by the learned classifier and by the PatientSpace graph structure, demonstrating that clinically relevant disease patterns are intrinsically encoded in the representation.

Ablation experiments were conducted to assess the contribution of multimodal inputs and supervision terms (Supplementary Tables A5 and A6). Overall, the multimodal configuration combining MRI and PET achieved the best and most stable performance across tasks. Unimodal models showed reduced performance, particularly for MRI-only models, whereas PET-only models remained relatively competitive in the binary CN versus DEM classification. Removing supervision terms also degraded performance, with the largest impact observed when removing the consistency regularization, particularly for the PatientSpace graph-based inference. These results highlight the importance of multimodal integration and consistency constraints for learning a robust and clinically meaningful latent representation.

| | PatientSpace | VAE-classifier | PET-CNN | AssemblyNet-AD-FTD |
|---|---|---|---|---|
| CN vs DEM | | | | |
| AUC | 0.977 [0.962 – 0.992] | **0.992 [0.983 - 0.998]** | 0.988 [0.976 - 0.996] | 0.963 [0.943 - 0.980] |
| Sens | 0.918 [0.880 – 0.957] | 0.929 [0.891 - 0.963] | **0.954 [0.924 - 0.980]** | 0.929 [0.891 - 0.960] |
| Spec | **0.990 [0.970 – 1.000]** | 0.990 [0.965 - 1.000] | 0.948 [0.896 - 0.989] | 0.856 [0.781 - 0.921] |
| BA | 0.954 [0.931 – 0.973] | **0.959 [0.938 - 0.977]** | 0.951 [0.925 - 0.977] | 0.892 [0.850 - 0.929] |
| CN vs AD vs FTD | | | | |
| BA | 0.859 [0.808 – 0.906] | 0.864 [0.814 - 0.911] | **0.879 [0.832 - 0.921]** | 0.823 [0.774 - 0.870] |
| CN - AUC | 0.978 [0.958–0.999] | **0.992 [0.983 - 0.998]** | 0.948 [0.895 - 0.990] | 0.963 [0.943 - 0.982] |
| CN - Sens | **0.990 [0.970–1.000]** | 0.990 [0.965 - 1.000] | 0.954 [0.923 - 0.980] | 0.866 [0.792 - 0.925] |
| CN - Spec | 0.918 [0.880–0.957] | 0.929 [0.891 - 0.964] | **0.954 [0.925–0.983]** | 0.913 [0.873 - 0.949] |
| AD - AUC | 0.970 [0.949–0.989] | 0.969 [0.950 - 0.986] | **0.973 [0.953 - 0.988]** | 0.944 [0.918 - 0.966] |
| AD - Sens | **0.907 [0.860–0.953]** | 0.907 [0.859 - 0.950] | 0.907 [0.857 - 0.949] | 0.820 [0.760 - 0.879] |
| AD - Spec | 0.916 [0.871–0.961] | 0.916 [0.868 - 0.957] | **0.930 [0.885 - 0.969]** | 0.867 [0.806 - 0.921] |
| FTD - AUC | 0.951 [0.907–0.995] | 0.951 [0.910 - 0.984] | **0.967 [0.927 - 0.991]** | 0.950 [0.920 - 0.976] |
| FTD - Sens | 0.696 [0.562–0.839] | 0.696 [0.561 - 0.816] | **0.783 [0.651 - 0.897]** | **0.783 [0.651 - 0.902]** |
| FTD - Spec | **0.988 [0.974–1.000]** | 0.988 [0.972 - 1.000] | 0.960 [0.933 - 0.983] | 0.943 [0.909 - 0.968] |

**Table 3.** Binary and multiclass classification performances.
Results are shown as value [confidence interval 95%]. AUC: Area under Curve; Sens.: Sensibility; Spec.: Specificity. BA: balanced accuracy. Confidence intervals were calculated using bootstrapping with 1,000 repetitions. Best results are in bold.

### External validation (SOCRATES dataset)

Diagnostic classification results on the SOCRATES external dataset are reported in Table 4. Both approaches maintained strong performance, confirming the generalizability of the learned representation across independent cohorts.

In the binary CN vs DEM classification, both PatientSpace and the VAE-classifier achieved identical AUC values (0.975). PatientSpace showed higher sensitivity for dementia detection (0.975), whereas the VAE-classifier achieved higher specificity for control subjects (0.947). Balanced accuracy reached 0.936 for the VAE-classifier.

In the multiclass classification task, both methods maintained high AUC values across diagnostic categories. PatientSpace demonstrated higher sensitivity for FTD detection (0.950), whereas the VAE-classifier showed slightly higher specificity for AD and CN. Overall classification performance remained consistent with results obtained on the internal test set.

These findings confirm that both the latent classifier and the PatientSpace graph-based inference generalize well across datasets, supporting the robustness of the learned representation.

| | PatientSpace | VAE-classifier |
|---|---|---|
| CN vs DEM | | |
| BA | 0.882 [0.777 – 0.970] | **0.936 [0.860 – 0.988]** |
| AUC | **0.975 [0.938 – 1.000]** | 0.975 [0.929 – 1.000] |
| Sens | **0.975 [0.927 – 1.000]** | 0.925 [0.825 – 1.000] |
| Spec | 0.789 [0.606 – 0.973] | 0.947 [0.824 – 1.000] |
| CN vs AD vs FTD | | |
| BA | 0.880 [0.790 – 0.954] | **0.899 [0.818 – 0.967]** |
| CN - AUC | **0.975 [0.938 – 1.000]** | 0.975 [0.935 – 1.000] |
| CN - Sens | 0.789 [0.606 – 0.973] | **0.947 [0.826 – 1.000]** |
| CN - Spec | **0.975 [0.927 – 1.000]** | 0.925 [0.833 – 1.000] |
| AD - AUC | 0.969 [0.915 – 1.000] | **0.985 [0.955-1.000]** |
| AD - Sens | **0.900 [0.769 – 1.000]** | 0.850 [0.667 – 1.000] |
| AD - Spec | 0.923 [0.839 – 1.000] | **0.974 [0.914 – 1.000]** |
| FTD - AUC | 0.987 [0.952 – 1.000] | **0.990 [0.967 – 1.000]** |
| FTD - Sens | **0.950 [0.854 – 1.000]** | 0.900 [0.762 – 1.000] |
| FTD – Spec | 0.923 [0.839 – 1.000] | **0.949 [0.968 – 1.000]** |

**Table 4.** Binary and multiclass classification performances on external dataset.

Results are shown as value [confidence interval 95%]. AUC: Area under Curve; Sens.: Sensibility; Spec.: Specificity. BA: balanced accuracy. Confidence intervals were calculated using bootstrapping with 10,000 repetitions.

### 3.2.2. Individual characterization in PatientSpace

Graph-based predictions of imaging biomarkers showed moderate to strong correlations with ground-truth measurements (supplementary Table A3).

For global brain volumes, correlations were strongest for CSF ($r = 0.71$) and gray matter ($r = 0.64$) (Figure 4). In AD-related regions, moderate to strong correlations were observed in the hippocampus, precuneus, anterior cingulate, and angular gyrus. Weaker correlations were observed in the entorhinal and posterior cingulate cortices. For FTD-related regions, the insula and middle temporal gyrus showed strong correlations, whereas frontal regions displayed weaker associations.

SUVR predictions showed generally stronger correlations, particularly in AD-related regions such as the precuneus ($r = 0.77$) and angular gyrus ($r = 0.80$) (Figure 4).

MMSE stage prediction achieved a balanced accuracy of 0.56, well above the chance level of 0.25 for a four-class problem (Figure 5). Importantly, severe dementia cases were never misclassified as no or questionable dementia. Finally, random subject pairings exhibit significantly larger MMSE differences than nearest-neighbor pairs (Wilcoxon signed-rank test, $p < 0.001$) (Figure A5).

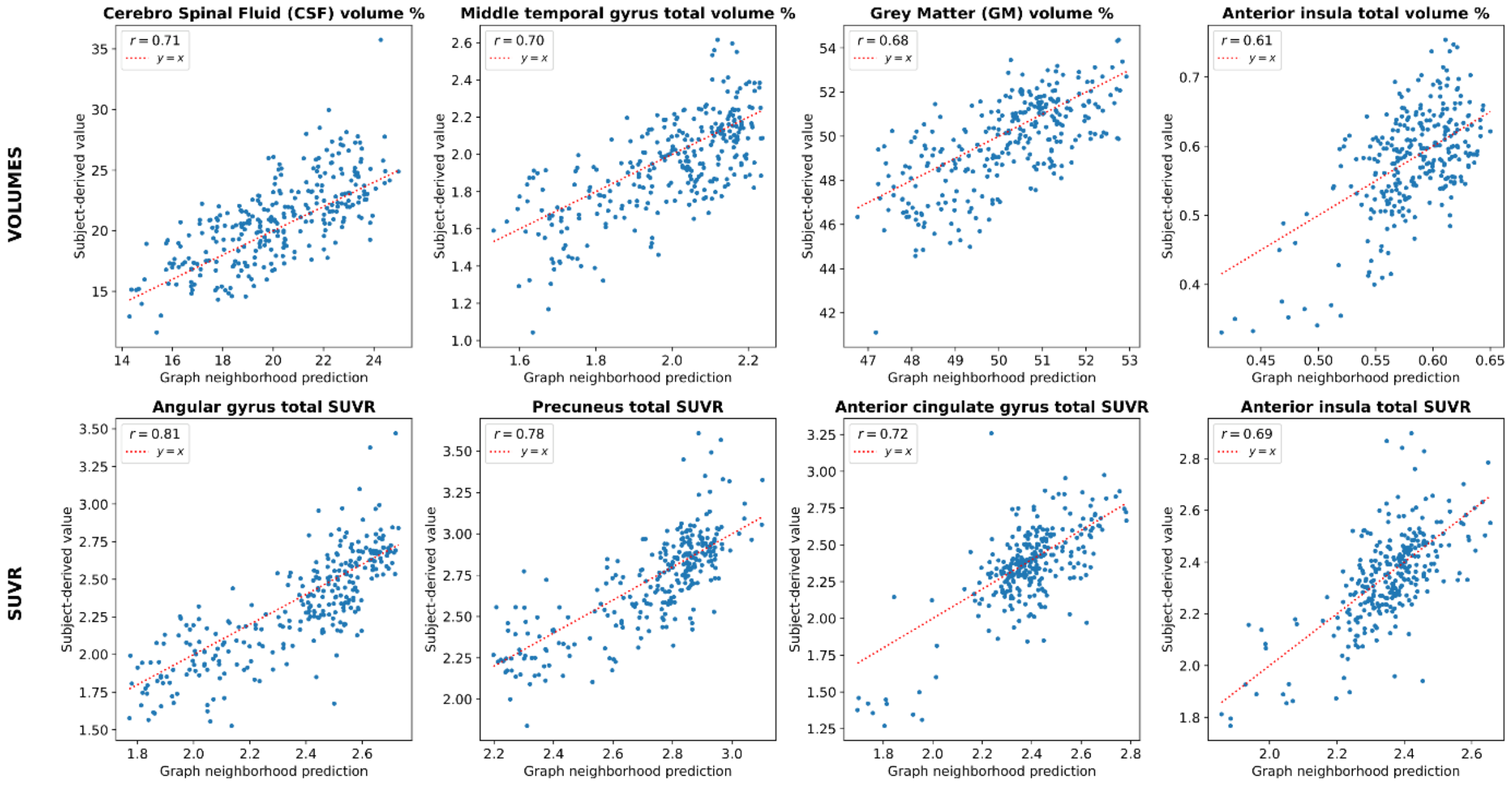

**Figure 4.** Pearson’s correlation between graph-neighborhood predictions and subject-derived normalized brain volumes (MRI) and SUVR values (PET). For clarity, only the four regions with the strongest correlations are shown for each modality.

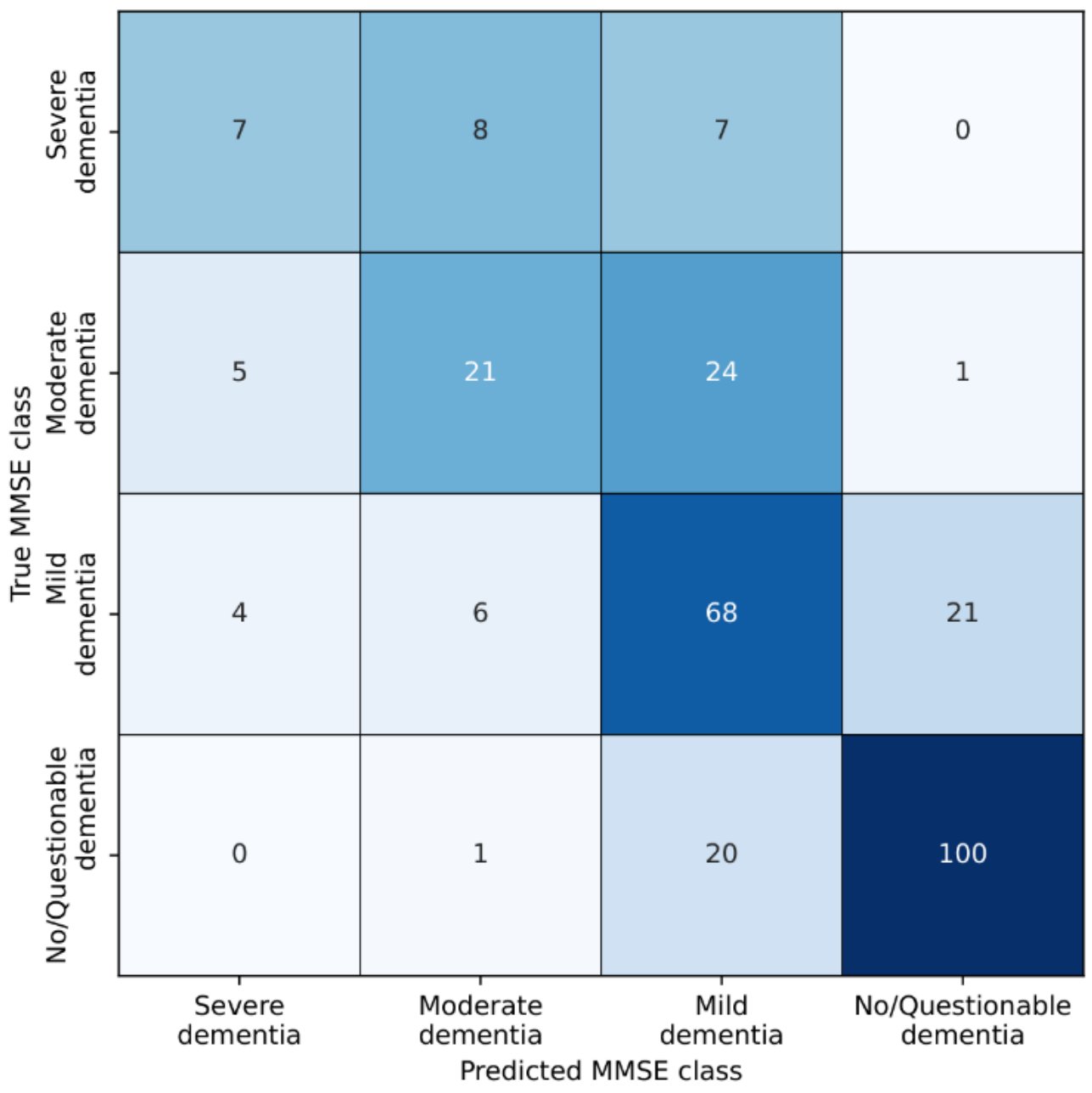

**Figure 5.** Prediction of MMSE-based dementia severity classes.

## 3.3. MCI progression analysis (MEMENTO cohort)

### 3.3.1. Baseline heterogeneity

Projection of MCI subjects into PatientSpace revealed strong heterogeneity in disease trajectories (Figure 6). Among converters MCI, 61% were assigned to neurodegeneration-related clusters, whereas 89% of non-converters MCI subjects were assigned to CN-like clusters. Clusters AD#1, AD#2, AD#5, and FTD#1 contained very few projected MCI subjects and were excluded from further analyses ($n = 0$, $n = 1$, $n = 6$, and $n = 1$, respectively). The distribution of projected MCI patients across clusters is detailed in supplementary material (supplementary Table A4). Age, APOE ε4 status, and several cognitive measures differed across clusters. MCI subjects projected into AD-like clusters generally showed poorer cognitive performance compared with those projected into CN clusters. In particular, clusters AD#3 and AD#4 showed the highest proportions of converters (68.2% and 58.2%, respectively), whereas conversion rates were markedly lower in CN clusters, especially in CN#1 (2.3%) and CN#2 (9.6%). Subjects projected into AD-related clusters also exhibited lower memory performance, reflected by reduced RI/RL and DMS48 scores, compared with individuals mapped to CN clusters. Executive function scores followed a similar trend, with higher completion times in the Trail Making Tests among AD-like clusters. APOE ε4 carriers were also more frequent in AD-related clusters, particularly in AD#3 (59.1%) and AD#4 (48.0%), compared with CN clusters.

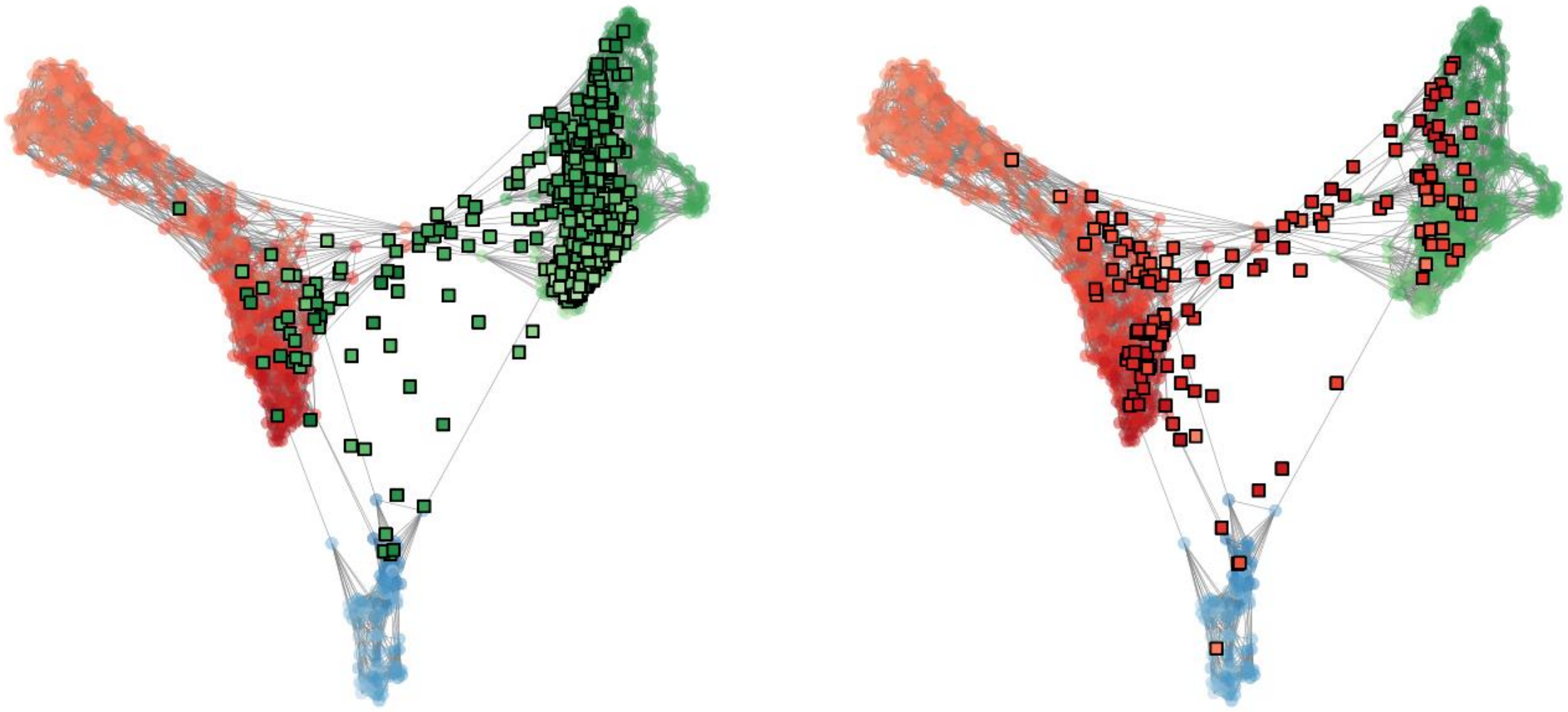

**Figure 6.** Projection of MCI subjects into the PatientSpace.
For visualization purposes, stable MCI subjects are shown on the left and progressing MCI subjects on the right. Green squares represent stable MCI, and red squares represent MCI progressors. Circles correspond to PatientSpace subjects : green (CN), red (AD), and blue (FTD).

Kaplan–Meier survival analysis revealed significant differences in conversion risk across projection clusters ($p < 0.001$) (Figure 7). Among CN clusters, MCI subjects projected into CN#1 exhibited the lowest risk of progression, followed by CN#2 and CN#3. In contrast, subjects projected into AD-related clusters showed substantially higher conversion rates. Within AD clusters, a borderline difference was observed between AD#3 and AD#4 ($p = 0.05$), with earlier conversion in AD#3 (median 30 months) compared with AD#4 (34.8 months).

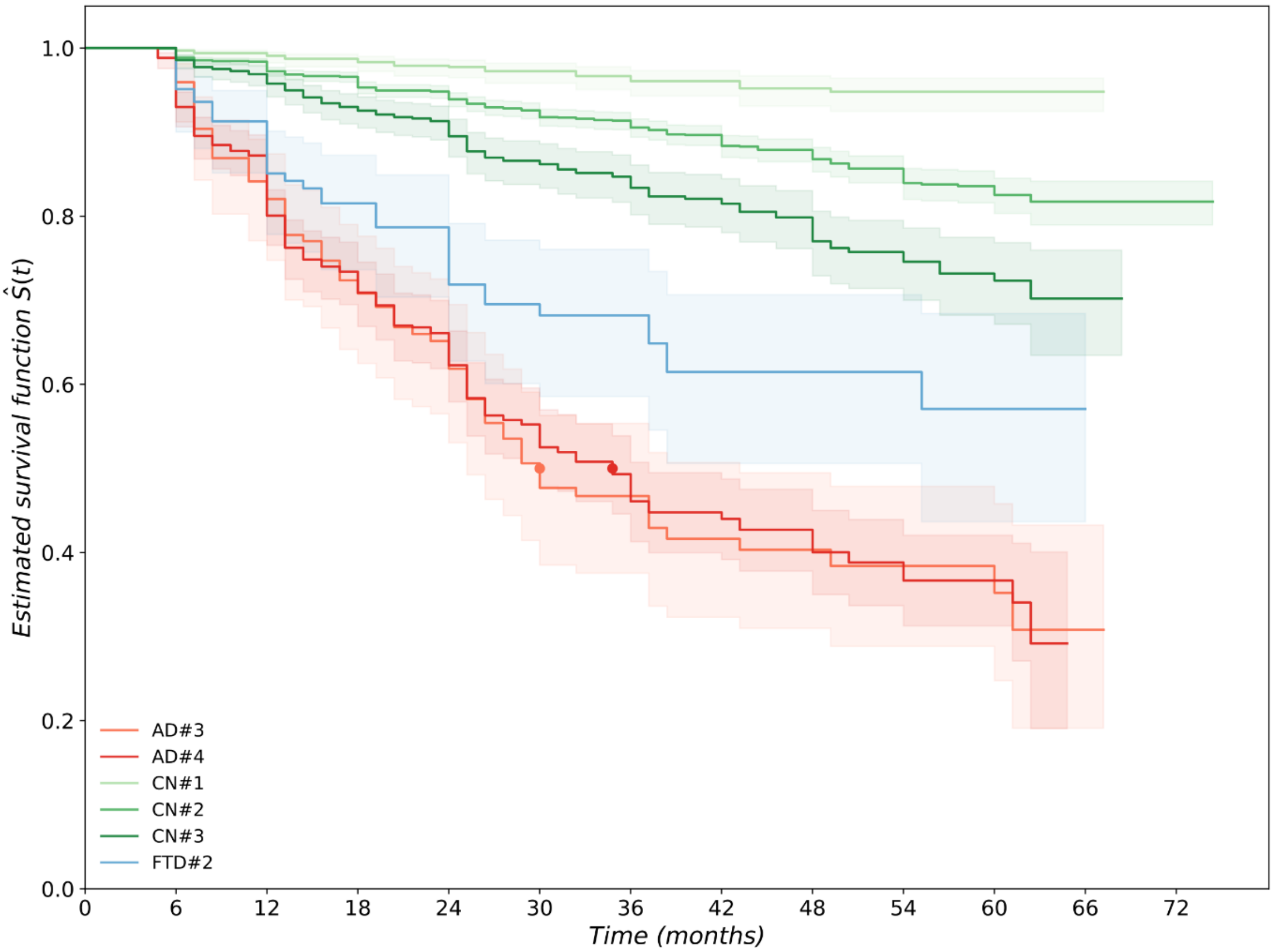

**Figure 7. Kaplan–Meier survival analysis of dementia progression in MCI subjects.**
MCI subjects were projected into PatientSpace clusters as follows : AD#3 (n = 22), AD#4 (n = 98), CN#1 (n = 87), CN#2 (n = 344), CN#3 (n = 95), and FTD#2 (n = 19).

### 3.3.2. Longitudinal trajectories of MCI converters

Transition matrices (Figure 8) showed distinct trajectories for stable and converting MCI subjects. Non-converters MCI subjects largely remained within CN clusters, with frequent transitions between CN#1 and CN#2. Among non-converters MCI subjects initially projected into the AD#3 cluster, 66% reverted to a CN cluster, whereas only 24% of those in the AD#4 cluster exhibited such a reversion. Additionally, non-converters MCI subjects associated with the FTD#2 cluster had a 33% chance of reverting to a CN cluster. Conversely, converters MCI showed progressive transitions from CN clusters toward neurodegeneration-related clusters, with no observed transitions back to CN clusters once subjects entered AD- or FTD-related clusters.

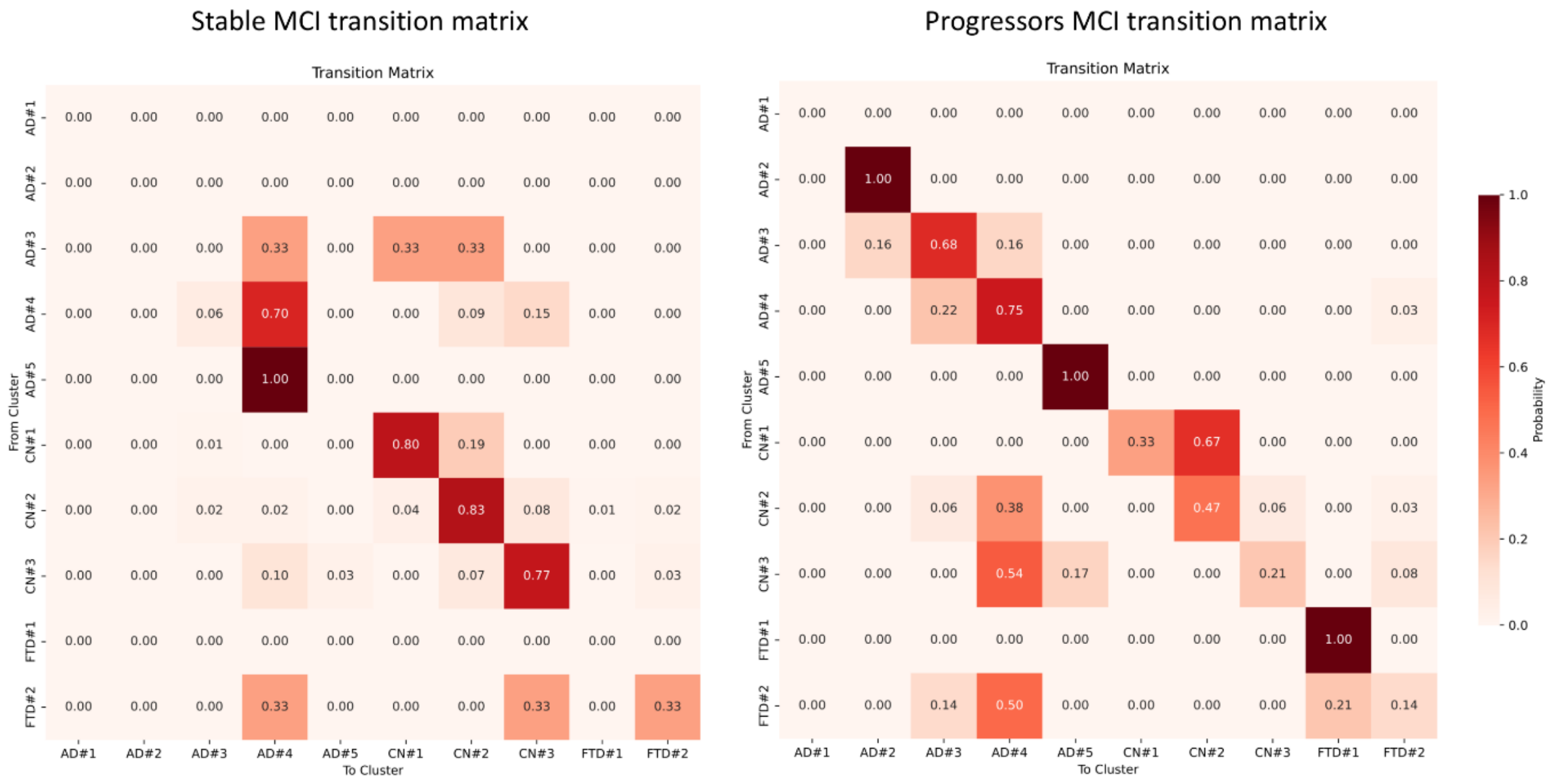

**Figure 8.** Transition matrices for non-converters MCI (left) and converters MCI (right).
Values represent the probabilities of transitions between PatientSpace clusters over time.

# 4. Discussion

We introduced PatientSpace, a graph-based multimodal latent representation framework designed to characterize AD and FTD heterogeneity using T1w MRI and FDG-PET. Built upon a structured variational autoencoder, PatientSpace organizes patients in a latent space where neighborhood relationships reflect similarities in neuroimaging phenotypes. This representation enables both population-level exploration of disease structure and individual-level interpretation through graph-based inference.

Our results show that PatientSpace captures meaningful heterogeneity across CN, AD, and FTD populations. The latent representation revealed distinct disease clusters associated with specific neuroimaging patterns, demonstrated robustness across resampling procedures, and enabled clinically relevant predictions at the individual level. Furthermore, projection of subjects with MCI into the latent graph revealed associations between cluster membership and risk of progression to dementia, suggesting that the learned representation captures biologically relevant disease trajectories.

Together, these findings highlight the potential of PatientSpace as an interpretable framework for analyzing AD and FTD heterogeneity and progression.

## 4.1. Methodological advances

PatientSpace extends previous representation-learning approaches by integrating multimodal latent representation learning with patient-level graph construction within a unified framework.

The main contribution of this work is therefore not the introduction of a novel VAE architecture itself, but rather the design of a framework that organizes multimodal neuroimaging data into clinically interpretable patient relationships. Specifically, PatientSpace combines : (i) multimodal representation learning from structural MRI and FDG-PET, where shared latent variables define the patient representation while modality-specific variables preserve complementary information ; (ii) latent-space organization through supervision and neuroimaging-driven consistency constraints ; and (iii) graph-based patient reasoning using probabilistic similarities between latent representations. Compared with most previous studies focusing on heterogeneity within a single neurodegenerative disease (Kang et al., 2024; Park et al., 2017; Poulakis et al., 2018), our framework jointly models multiple diagnoses within a shared latent space. In this setting, the supervised objective encourages diagnosis-specific organization of the latent representation, improving inter-diagnosis separation, whereas the self-supervised consistency objective preserves continuous intra-diagnosis variability beyond categorical labels. Together with the reconstruction objective, these complementary constraints enable PatientSpace to capture both disease-level differences and subject-specific heterogeneity within a unified representation.

The multimodal VAE was selected as the representation backbone because it jointly captures structural and metabolic signatures of neurodegeneration while flexibly integrating MRI and FDG-PET without imposing strict symmetry between modalities. This is particularly relevant in neurodegenerative diseases, where FDG-PET may detect early metabolic dysfunction whereas MRI often reflects later structural degeneration and disease severity (Del Sole et al., 2017). In addition, the probabilistic latent formulation enables representation of both inter-diagnosis separation and intra-diagnosis heterogeneity and is well suited to modeling the progressive and non-linear trajectories characteristic of neurodegenerative diseases.

Purely unsupervised representations, however, rarely align spontaneously with clinically meaningful dimensions (Figure A6) (Ilse et al., 2020). PatientSpace therefore incorporates diagnosis and age through conditional priors and auxiliary prediction objectives to encourage latent organization along clinically relevant axes. Diagnosis promotes separation between neurodegenerative syndromes, whereas age captures physiological variability and disease progression, including differences between early-onset and late-onset forms (Tellechea et al., 2018). Importantly, labels were not used during graph construction, clustering, projection of unseen subjects, or neighborhood aggregation. Supervision therefore acts only as an inductive bias during representation learning, rather than as an explicit constraint during downstream graph-based analyses.

To preserve the substantial heterogeneity observed in AD and FTD (Dubois et al., 2023), we additionally introduced a consistency regularization term encouraging patients with similar neuroimaging patterns to occupy nearby latent regions. This neuroimaging-driven similarity constraint shapes the geometry of PatientSpace and enables construction of a patient graph in which spatial proximity reflects biological resemblance (Figure 6). Ablation experiments demonstrated that this component had the strongest impact on latent organization and predictive performance (Tables A5 and A6). Moreover, although diagnosis and age contributed to latent-space structuring, the persistence of disease organization in unsupervised and supervision-ablated variants suggests that PatientSpace captures underlying neuroimaging-driven structure rather than merely reproducing supervision signals.

Finally, because each subject is represented as a latent probability distribution rather than a deterministic embedding, patient similarities can be computed probabilistically while accounting for uncertainty. This probabilistic organization directly supports graph-based reasoning and neighborhood aggregation, distinguishing PatientSpace from conventional latent representation approaches that do not explicitly model patient-to-patient relationships.

## 4.2. Disease subtypes and cluster interpretation

Clustering of the PatientSpace graph revealed seven neurodegeneration-related clusters, including five AD clusters and two FTD clusters.

Within AD, clusters corresponded broadly to known clinical and biological subtypes. AD#1 and AD#2 corresponded to early-onset AD (EOAD), while AD#4 and AD#5 reflected late-onset AD (LOAD). Notably, EOAD clusters showed lower MMSE scores, consistent with the more aggressive clinical course often observed in early-onset disease (Koedam et al., 2010). Two main neuroimaging patterns were identified : a typical temporo-parietal atrophy pattern and a minimal atrophy pattern, consistent with previous subtype studies (Kang et al., 2024; Poulakis et al., 2018). FDG-PET findings supported these interpretations, with clusters showing characteristic metabolic patterns previously reported in AD (Levin et al., 2021).

Unlike several prior studies that reported atypical AD subtypes (Kang et al., 2024; Park et al., 2017; Poulakis et al., 2018), most clusters in our study displayed classical temporo-parietal involvement. Several methodological differences may explain this. First, our model relied exclusively on neuroimaging data, whereas many subtype studies integrate cognitive or genetic features. Second, our framework emphasizes structured representation learning rather than optimizing clustering itself. Third, our dataset combined multiple clinical cohorts, reflecting real-world diagnostic heterogeneity. Finally, age was explicitly modeled rather than regressed out, which may influence the organization of the latent space.

Beyond AD, two distinct FTD clusters were identified. One cluster displayed the characteristic frontal hypometabolism and atrophy associated with behavioral variant FTD (bvFTD), while the other showed predominant temporal involvement and included most semantic variant (SV) and progressive non-fluent aphasia (PNFA) cases. These findings are consistent with established neuroimaging phenotypes of FTD (Peet et al., 2021).

Interestingly, the temporal-predominant FTD cluster was located near AD clusters in the latent space, highlighting the well-known overlap between AD and FTD phenotypes. This proximity may reflect heterogeneity within bvFTD, including the presence of amnestic variants that can resemble AD clinically and neuroanatomically (Bertoux et al., 2018, 2014).

Cluster robustness analyses further supported the stability of these findings. Bootstrapping experiments showed substantial agreement between clustering solutions, with an ARI of 0.61 (IQR : 0.58–0.66) and an AMI of 0.79 (IQR : 0.77–0.81). Importantly, the number of clusters remained consistent across resampling iterations, with five AD clusters, two FTD clusters, and three CN clusters identified in all runs. Variability was primarily observed within the AD population, whereas CN and FTD clusters remained highly stable. These results support the robustness of the PatientSpace organization.

## 4.3. Patient-level characterization

A key strength of PatientSpace lies in its inherent interpretability, which is critical for clinical applications of machine learning. Unlike conventional deep learning models that produce predictions without transparent reasoning, PatientSpace provides a graph-based representation in which each patient is embedded within a neighborhood of individuals with similar neuroimaging profiles.

This structure enables intuitive exploration of patient-level similarity. For example, a new subject with T1w MRI and FDG-PET scans can be projected into the latent space to identify nearby individuals with similar imaging patterns. Clinicians can then interpret this proximity in terms of diagnosis, disease severity, or progression risk. The graph structure therefore provides a transparent link between individual patients and population-level neuroimaging patterns.

Consistent with this interpretation, PatientSpace enabled accurate prediction of imaging biomarkers and cognitive severity. Graph-based neighborhood inference showed strong correlations between predicted and observed structural volumes and metabolic measures, particularly in key AD regions such as the precuneus and angular gyrus. Similarly, MMSE stage prediction demonstrated meaningful clinical consistency, with severe dementia cases never being misclassified as cognitively normal.

These findings illustrate how PatientSpace enables clinically interpretable reasoning at the individual level, bridging data-driven modeling and patient-centered analysis.

## 4.4. Longitudinal trajectories in MCI

Projection of MCI subjects from the independent MEMENTO cohort into PatientSpace revealed strong associations between cluster membership and dementia conversion.

Few MCI subjects were projected into clusters associated with younger or more advanced disease stages, such as AD#1 and AD#2, reflecting differences in both age distribution and disease severity. Similarly, very few MCI subjects mapped to the FTD#1 cluster, likely due to differences in neuroimaging patterns between prodromal AD and bvFTD.

MCI subjects projected into clusters associated with neurodegeneration exhibited higher rates of conversion to dementia, whereas those mapped to CN clusters remained largely stable. These findings align with the underlying neuroimaging patterns observed in each cluster and are consistent with previous reports linking early neurodegenerative changes to increased risk of clinical progression (Planche et al., 2021).

Interestingly, survival analysis revealed a borderline difference in progression between AD#3 and AD#4 clusters despite similar neuroimaging patterns. MCI subjects projected into AD#3 tended to convert earlier than those projected into AD#4. This difference may reflect the higher proportion of early-onset AD cases in AD#3, consistent with reports of faster clinical decline in EOAD (Tellechea et al., 2018).

Transition matrix analysis further showed that cluster membership remained relatively stable over time, with most subjects following monotonic trajectories from CN clusters toward neurodegeneration-related clusters. No reversions to CN clusters were observed among converters, consistent with the progressive nature of neurodegenerative diseases. These findings align with prior studies showing that converters MCI often already exhibit detectable metabolic or structural abnormalities (Misra et al., 2009; Pagani et al., 2017).

Altogether, these results support the potential of PatientSpace as a tool for monitoring disease progression and staging prodromal neurodegenerative conditions.

## 4.5. Limitations and perspectives

Several limitations should be acknowledged.

First, the current framework requires complete multimodal imaging data, which may limit applicability in clinical settings where some modalities are missing. Future work should explore strategies for handling incomplete data.

Second, the dataset composition may introduce site-specific biases, as no center contributed subjects across all diagnostic groups. For example, Lille University Hospital did not include cognitively normal individuals. Such imbalances are common in clinical datasets and highlight the importance of future multicenter harmonization strategies.

Third, our study focused on T1w MRI and FDG-PET. While these modalities remain widely used reference standards for assessing neurodegeneration (Chételat et al., 2020; Del Sole et al., 2017), other imaging modalities and biomarkers—such as diffusion MRI, functional MRI, amyloid or tau PET, and emerging blood-based biomarkers, and cognitive scores—could provide complementary information. However, the absence of harmonized cognitive scores and genetic information across datasets represents an important limitation of this work. Although cognitive measures such as the MMSE or CDR are valuable for assessing clinical severity, they were not consistently available across cohorts or diagnoses. Similarly, genetic factors were not uniformly collected for all subjects or across all datasets, preventing their integration into the multimodal embedding. Importantly, the heterogeneous pattern of missingness across sites and diagnostic groups may introduce potential bias, as the availability of these variables is not independent of acquisition site or disease category. These missing modalities may limit the completeness of the learned representations and highlight the need for future studies incorporating more comprehensive multimodal clinical, imaging, and biological data.

Finally, our analysis was restricted to AD and FTD. Extending the framework to include additional neurodegenerative disorders such as Lewy body dementia or Parkinson’s disease-related syndromes would further increase its clinical utility.

# 5. Conclusion

We introduced PatientSpace, a multimodal graph-based latent representation framework that captures AD and FTD heterogeneity using T1w MRI and FDG-PET. The proposed approach reveals clinically meaningful disease clusters and enables interpretable patient-level analysis through neighborhood relationships in the latent space. Projection of MCI subjects further demonstrated its ability to capture trajectories associated with dementia progression.

## ACKNOWLEDGMENTS

Data collection and sharing for the Alzheimer's Disease Neuroimaging Initiative (ADNI) is funded by the National Institute on Aging (National Institutes of Health Grant U19AG024904). The grantee organization is the Northern California Institute for Research and Education. In the past, ADNI has also received funding from the National Institute of Biomedical Imaging and Bioengineering, the Canadian Institutes of Health Research, and private sector contributions through the Foundation for the National Institutes of Health (FNIH) including generous contributions from the following: AbbVie, Alzheimer’s Association; Alzheimer’s Drug Discovery Foundation; Araclon Biotech; BioClinica, Inc.; Biogen; BristolMyers Squibb Company; CereSpir, Inc.; Cogstate; Eisai Inc.; Elan Pharmaceuticals, Inc.; Eli Lilly and Company; EuroImmun; F. Hoffmann-La Roche Ltd and its affiliated company Genentech, Inc.; Fujirebio; GE Healthcare; IXICO Ltd.; Janssen Alzheimer Immunotherapy Research & Development, LLC.; Johnson & Johnson Pharmaceutical Research & Development LLC.; Lumosity; Lundbeck; Merck & Co., Inc.; Meso Scale Diagnostics, LLC.; NeuroRx Research; Neurotrack Technologies; Novartis Pharmaceuticals Corporation; Pfizer Inc.; Piramal Imaging; Servier; Takeda Pharmaceutical Company; and Transition Therapeutics.

Data collection and sharing for this project was funded by the Frontotemporal Lobar Degeneration Neuroimaging Initiative (National Institutes of Health Grant R01 AG032306). The study is coordinated through the University of California, San Francisco, Memory and Aging Center. FTLDNI data are disseminated by the Laboratory for NeuroImaging at the University of Southern California.

Independent of this work, Nicolas Villain received research support from Fondation Bettencourt-Schueller, Fondation Servier, Union Nationale pour les Intérêts de la Médecine (UNIM), Fondation Claude Pompidou, Fondation Alzheimer, Banque Publique d'Investissement, Lion’s Club Alzheimer and Fondation pour la Recherche sur l’Alzheimer; travel grant from the Movement Disorders Society, Merz-Pharma, UCB Pharma, and GE Healthcare SAS; is an unpaid local principal investigator or sub-investigator in NCT05531526 (AR1001, AriBio), NCT06079190 (AL101, GSK), NCT04241068 and NCT05310071 (aducanumab, Biogen), NCT05399888 (BIIB080, Biogen), NCT03352557 (gosuranemab, Biogen), NCT04592341 (gantenerumab, Roche), NCT03887455 (lecanemab, Eisai), NCT03828747 and NCT03289143 (semorinemab, Roche), NCT04619420 (JNJ-63733657, Janssen – Johnson & Johnson), NCT06544616 (JNJ-64042056, Janssen – Johnson & Johnson), NCT04374136 (AL001, Alector), NCT04592874 (AL002, Alector), NCT04867616 (bepranemab, UCB Pharma), NCT04777396 and NCT04777409 (semaglutide, Novo Nordisk), NCT05469360 (NIO752, Novartis), NCT06647498 (remternetug, Washington University School of Medicine); is the unpaid French national coordinator in NCT05564169 (VHB937, Novartis); has given unpaid lectures in symposia organized by Eisai and the Servier Foundation; has been an unpaid expert for Janssen – Johnson & Johnson, Eli-Lilly, Novartis.

## Declaration of competing interest

The authors declare the following financial interests/personal relationships which may be considered as potential competing interests : Dorian Manouvriez reports financial support was provided by SIEMENS HEALTHCARE SAS. If there are other authors, they declare that they have no known competing financial interests or personal relationships that could have appeared to influence the work reported in this paper.

## CRediT authorship contribution statement

**Dorian Manouvriez**: Writing - original draft, Visualization, Validation, Software, Methodology, Investigation, Formal Analysis, Conceptualization. **Renaud Lopes**: Writing - review & editing, Supervision, Project administration, Methodology, Conceptualization. **Grégory Kuchcinski**: Writing - review & editing, Methodology, Conceptualization. **Vincent Roca**: Writing - review & editing, Methodology, Conceptualization. **Simon Lecerf**: Writing - review & editing, Data curation, Resources. **Hélène Lahousse**: Writing - review & editing. **Antoine Rogeau**: Writing - review & editing. **Nicolas Villain**: Writing - review & editing. **Aurélie Kas**: Writing - review & editing. **Nadya Pyatigorskaya**: Writing - review & editing. **Mathilde Nguyen**: Writing - review & editing. **Sonja Petrovic**: Writing - review & editing, Methodology. **James H. Cole**: Writing - review & editing. **Mariam Zabihi**: Writing - review & editing. **Maxime Bertoux**: Writing - review & editing. **Thibaud Lebouvier**: Writing - review & editing. **Barnabé Hache**: Writing - review & editing.